\documentclass{article}

\PassOptionsToPackage{numbers, compress}{natbib}

\usepackage[main, final]{neurips_2026}
\usepackage{authblk}
\usepackage{hyperref}

\usepackage[utf8]{inputenc} 
\usepackage[T1]{fontenc}    
\usepackage{url}            
\usepackage{booktabs}       
\usepackage{amsfonts}       
\usepackage{nicefrac}       
\usepackage{microtype}      
\usepackage{xcolor}         
\usepackage{amsmath}
\usepackage{graphicx} 
\usepackage{multirow} 
\usepackage{makecell}   
\usepackage{array}      
\usepackage{threeparttable}
\usepackage{caption}
\usepackage{tabularx}
\usepackage{ragged2e} 
\usepackage{algorithm}
\usepackage{algpseudocode} 
\usepackage{amssymb}
\usepackage{tcolorbox}       
\usepackage{listings}        

\title{Anymotion: A Dataset, Benchmark, and Baseline for Controllable Human Motion Editing }

\author{Haiyang Yan$^{1,2}$\thanks{Contributed equally to this work. $^\dagger$Corresponding author.}}
\author{Jianxin Sun$^{3,*}$}
\author{Yuhan Wu$^{3,4}$}
\author{Libin Wang$^{3,\dagger}$}
\author{Zhiwei Li$^{1}$}
\author{Man Zhang$^{4}$}
\author{Jingdong Chen$^{3}$}
\author{DanDan Zheng$^{3,\dagger}$}

\affil{$^1$Institute of Automation, Chinese Academy of Sciences}
\affil{$^2$School of Future Technology, University of Chinese Academy of Sciences}
\affil{$^3$Ant Group \quad $^4$Beijing University of Posts and Telecommunications}

\begin{document}

\maketitle

\begin{abstract}

Human motion change is currently hindered by the lack of large-scale datasets, comprehensive benchmarks, and robust algorithms capable of handling diverse motion requirements. To address these gaps, we propose AnyMotion, a novel open-world paradigm for highly controllable and identity-consistent human motion editing across arbitrary scenes and actions.
Our contributions are two-fold. First, we establish a hierarchical label taxonomy covering six major categories and 527 fine-grained classes, and curate HME-1M, a large-scale dataset containing 1.04 million editing quadruplets via systematic data balancing, cleaning, and reverse construction. 
Second, we introduce the Skeleton Chain-of-Thought (SCoT) framework, a two-stage pipeline consisting of motion reasoning and guided generation. In the reasoning stage, a multimodal large language model serves as a cognitive planner to derive target skeletal keypoints and MetaQueries. These outputs subsequently function as explicit structural and semantic priors, providing the necessary guidance for the diffusion transformer to perform high-fidelity motion generation.
Finally, built upon our label taxonomy, we present Human Motion-Bench, the first motion-centric benchmark equipped with multi-category fine-grained evaluation metrics. 
Extensive experiments demonstrate that AnyMotion achieves state-of-the-art performance across diverse editing scenarios.

\end{abstract}

\section{Introduction}
Human motion change has broad application potential in digital content creation~\cite{zhu2023human}, virtual avatar control~\cite{zhang2024motion}, and film post-production~\cite{zhang2025generative}. However, early formulations~\cite{shi2024motion,zhang2025tora,liu2025step1x} of this task are largely video-driven and typically assume static backgrounds and temporally continuous motions. Such assumptions restrict models to small, smooth motion transitions and make them ill-suited for non-contiguous, cross-scene motion editing, which significantly diverges from the high-degree-of-freedom editing demands observed in open environments such as social media. Recent advances in multimodal large language models (MLLMs)~\cite{wu2025qwen,flux-2-2025,deng2025emerging}, particularly in fine-grained instruction understanding and high-fidelity generation, provide a key opportunity to overcome these constraints. Motivated by this progress, we redefine the human motion change task as an open-world paradigm that aims to edit human motions while preserving identity consistency, enabling "any scene, any action" editing.

Despite its importance, progress on human motion change has been fundamentally constrained by the lack of high-quality training data and systematic evaluation benchmarks. From the data perspective, existing methods~\cite{rotstein2025pathways,wan2025motionedit,cao2025instruction} typically construct training samples by sampling adjacent frames from real or generated videos. These samples mainly capture small and continuous displacements under nearly static backgrounds, making them inadequate for modeling large pose variations or scene changes required by realistic editing scenarios. Meanwhile, current mainstream benchmarks~\cite{liu2025step1x,jiang2026geditbench,wan2025motionedit} contain extremely limited samples related to human motion change, with narrow motion categories and small pose variations. Furthermore, there is still no fine-grained evaluation protocol that assesses generation quality across different motion categories. The combination of biased data distributions and incomplete evaluation dimensions substantially hinders progress toward highly flexible and controllable motion editing.

To fill the gap of large-scale real-scene human motion editing data, we construct Human Motion Edit-1M (HME-1M), a dataset containing 1.04 million high-quality samples. We first establish a hierarchical annotation taxonomy covering 527 motion categories. Through scene- and pose-aware clustering, we perform balanced down-sampling for dominant categories and targeted augmentation for underrepresented ones to alleviate the long-tail distribution. We then treat real images as target motion images and employ multimodal large models to inversely construct the corresponding source images and editing instructions, followed by strict quality control for the generated editing pairs. To enable comprehensive evaluation, we further introduce Human Motion-bench based on the same taxonomy, which contains real human images from diverse scenes and editing instructions spanning rich motion categories. We also design a fine-grained evaluation protocol that measures both overall image quality and motion accuracy conditioned on motion categories.

To enable accurate and highly controllable target motion generation, we introduce the Skeleton Chain-of-Thought (SCoT) paradigm. Departing from conventional single-step "instruction-to-pixel" mappings, SCoT adopts a "think-before-generate" strategy that decouples high-level intent reasoning from low-level visual synthesis. 
Specifically, we fine-tune the MLLM to predict target skeletal keypoints alongside implicit MetaQuery features~\cite{pan2025transfer}. The explicit keypoints establish a precise structural prior, effectively bridging the gap between natural language instructions and concrete human poses, while the MetaQueries encode contextual semantics. These dual signals are jointly injected into a Diffusion Transformer (DiT) backbone as synergistic conditioning, ensuring anatomically plausible and instruction-faithful synthesis. Furthermore, the framework supports user-provided skeleton inputs during inference, enabling precise, fine-grained customization of pose and motion trajectories. In summary, our contributions are as follows:



\begin{itemize}
\item[$\bullet$] We transcend the conventional limits of motion editing --- long constrained by video-driven temporal continuity and static backgrounds --- and introduce AnyMotion, a new open-world paradigm that empowers freeform motion generation for any scene, any action.

\item[$\bullet$] For the first time, we establish a comprehensive pipeline covering data collection, construction, cleaning, and benchmarking for human motion change, delivering HME-1M (1.04M high-quality samples with a hierarchical motion taxonomy) and Human Motion-bench---the first benchmark with fine-grained metrics across motion categories, thereby filling the longstanding gaps in both data resources and evaluation.

\item [$\bullet$] We propose a SCoT paradigm that performs accurate motion reasoning and leverages semantic and structural guidance for controllable motion editing. Extensive experiments demonstrate that our approach achieves state-of-the-art performance, establishing a new standard for highly controllable, open-world human motion editing.

\end{itemize}

\section{Related Works}
\label{gen_inst}
\subsection{Human Motion Change}
Image editing~\cite{huang2024diffusion, hertz2023prompt, brooks2023instructpix2pix, kawar2023imagic} 
has evolved from early appearance-level attribute manipulation toward higher-level control 
over spatial structure and motion~\cite{zhang2023controlnet, huang2023composer, 
wang2023videocomposer, li2023gligen, mou2024t2iadapter}. Among these tasks, human motion editing aims to precisely modify the pose or action of a human subject according to textual instructions while strictly preserving identity consistency. However, progress in this area remains constrained by limitations in high-quality data construction, evaluation protocols, and methodologies.

Recent studies construct motion editing datasets from video sequences. InstructMove~\cite{cao2025instruction} and Step1X-Edit~\cite{liu2025step1x} rely on optical flow estimation and foreground segmentation to filter video frames, extracting samples that exhibit physically plausible motion and clear subject displacement. MotionEdit~\cite{wan2025motionedit} further expands the data source to high-quality generated videos, leveraging MLLMs for motion semantic verification and instruction refinement. Additionally, Frame2Frame~\cite{rotstein2025pathways} utilizes image-to-video models to construct smooth temporal transition paths on the image manifold, implicitly maintaining content consistency before and after editing. Despite these advances, such video-driven paradigms are inherently constrained by the temporal continuity of videos, making it difficult to cover real-world scenarios that involve cross-scene, large-scale, or discontinuous motion changes.

Meanwhile, existing image editing datasets and evaluation benchmarks (e.g., GEdit \cite{liu2025step1x} and GEdit-v2 \cite{jiang2026geditbench}) primarily emphasize instruction adherence, overall visual quality of the generated image, and visual consistency in non-edited regions. Motion change is typically treated as only one of many generic editing sub-tasks, lacking dedicated evaluation criteria for the physical plausibility of motion, as well as the accuracy of motion magnitude and direction. MotionEdit~\cite{wan2025motionedit} is the first to explicitly formulate motion image editing as an independent task and introduces a motion alignment score based on optical flow alignment. However, the human motion categories it covers remain limited, and it has not yet established fine-grained, structured evaluation standards tailored to different types of actions (e.g., full-body pose, facial expressions, or specialized sports movements), making it difficult to precisely assess the dynamic generation fidelity of editing models.

\begin{figure*}[!t]
\centering
\centerline{\includegraphics[width=1\columnwidth]{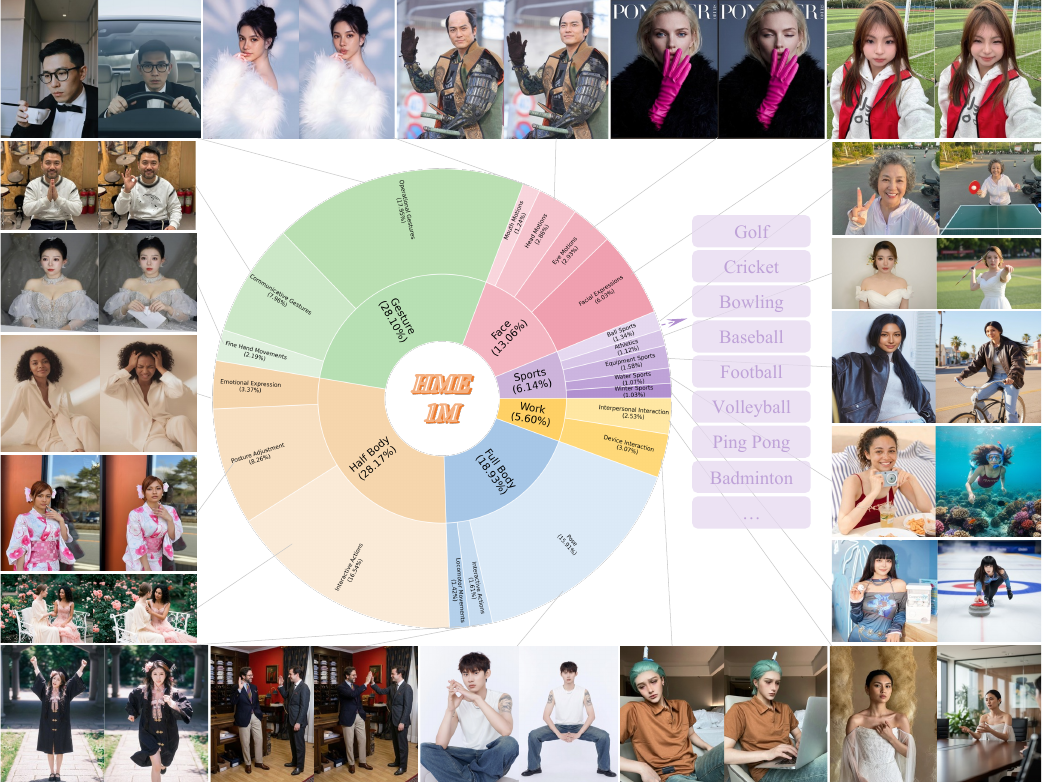}}
\caption{Label taxonomy and HME-1M dataset. The label taxonomy is organized into four levels and covers 527 actions across six major categories. Based on this taxonomy, we construct HME-1M, which contains 1.04M representative real images.}
\label{fig1.label}
\end{figure*}

\subsection{Pose-Guided Image Generation}
Pose-controlled image generation aims to synthesize target images with high visual fidelity and anatomically plausible human structures conditioned on explicit pose representations. With the rise of latent diffusion models (LDMs)~\cite{rombach2022high}, U-Net--based architectures~\cite{ho2020denoising,nichol2021improved,dhariwal2021diffusion}, exemplified by ControlNet~\cite{zhang2023controlnet} and T2I-Adapter~\cite{mou2024t2iadapter}, have become the dominant paradigm. However, this framework is inherently limited in modeling long-range dependencies, often leading to anatomical inconsistencies such as limb disconnections or joint misalignments under extreme poses or multi-person scenarios. 
Recently, Diffusion Transformers (DiT)~\cite{peebles2023scalable} have demonstrated stronger capabilities in conditional generation due to their global self-attention mechanisms and scalable tokenized representations, significantly improving structural coherence and conditioning flexibility. Representative works such as HumanDiT~\cite{gan2025humandit} encode pose conditions into structured tokens and inject them into the denoising process via cross-attention or adaptive layer normalization, effectively capturing long-range dependencies within human body topology. Nevertheless, these approaches largely rely on direct mappings from static pose representations and lack explicit reasoning or planning for complex editing instructions and underlying physical dynamics. As a result, they struggle to bridge the semantic--kinematic gap between high-level intent and low-level joint motion.

To address this limitation, we propose a hierarchical editing framework following a "think-before-generate" paradigm. This design decouples intent reasoning from pixel-level generation, enabling coordinated optimization between faithful instruction adherence and natural integration with environmental context in complex human pose editing scenarios.

\section{Dataset and Benchmark}
\label{Dataset Construction}

In this section, we focus on constructing a large-scale, high-quality image editing dataset for human motion change that is realistic and covers diverse scenes and action types. Section~\ref{Sec 3.1} introduces the construction of the human motion change label taxonomy. Section~\ref{Sec 3.2} describes the dataset construction pipeline. Section~\ref{Sec 3.3} presents the proposed HumanMotion Bench.

\subsection{Label Taxonomy}
\label{Sec 3.1}

We collect 1.77M high-quality real human motion images from the web and filter out samples with ambiguous or unclear action categories. We first employ Gemini 3.0 to annotate the human motions in these images and merge labels with highly similar semantics. The resulting label sets are then organized through hierarchical semantic clustering into a four-level taxonomy that covers six major categories: full-body actions, upper-body actions, facial expressions, hand gestures, sports, and actions related to work.

From the web-sourced images, we observe a noticeable lack of professional sports and occupational action labels within the initial taxonomy. We therefore supplement these categories with targeted actions, bringing the combined set of initial and supplementary labels to 840. After manual merging and deduplication, we obtain a final set of \textbf{527 fine-grained fourth-level labels} that span a wide range of everyday and professional human motions, as illustrated in Figure~\ref{fig1.label}.

The distribution of web-collected data exhibits a long-tail pattern, where some motion categories contain significantly more samples than others. Directly using such data for training may cause models to overfit to dominant classes. To address this issue, for categories containing more than 20k images, we perform clustering based on scene context and human pose features, followed by balanced sampling to retain 20k images per category while preserving diversity. For categories with fewer than 200 images, we synthesize additional data using the generative model Gemini 3.0, resulting in 90k newly generated images. This process yields a more balanced distribution across action categories.

\begin{figure*}[!t]
\centerline{\includegraphics[width=1\columnwidth]{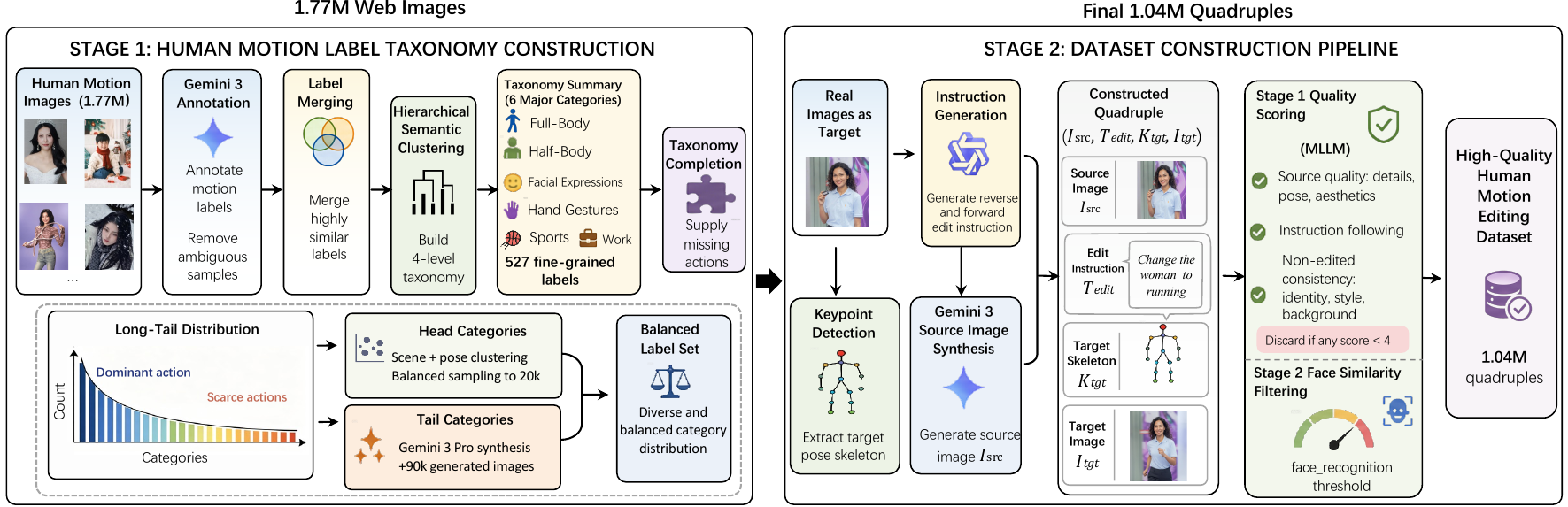}}
\caption{Pipeline of constructing the HME-1M dataset. We first build a hierarchical label taxonomy, which serves as the basis for balanced image sampling and supplementation, followed by the construction and quality control of image editing quadruplets.}
\label{fig2.pipeline}
\end{figure*}

\subsection{Dataset Construction Pipeline.}
\label{Sec 3.2}

To enable motion-controllable image editing, we construct quadruples consisting of a source image, editing instruction, target pose skeleton, and target image, as
\begin{equation}
(I_{src}, T_{edit},\mathcal{K}_{tgt},I_{tgt}).
\end{equation}
As shown in Figure~\ref{fig2.pipeline}, we use real images as target images, which ensures high-quality supervision, and detect their keypoints; we then reversely construct the corresponding source image and editing instruction. To generate diverse source images with large pose variations while avoiding logically inconsistent motion transitions, we first use Qwen3-VL-8B~\cite{bai2025qwen3} to generate a reverse editing instruction and the corresponding forward instruction for each image. Conditioned on these instructions, Gemini 3.0~\cite{team2024gemini} is then used to synthesize the corresponding source image.

\noindent\textbf{Two-stage filtering pipeline.}
Motivated by the demonstrated efficacy of MLLM-based data assessment~\cite{henriksson2025finerweb,chen2024your,cayir2025refine}, the initial stage employs Qwen3-VL-8B~\cite{bai2025qwen3} to score each sample pair along three critical dimensions using a five-point evaluation rubric. First, the overall quality of $I_{src}$ is assessed based on generation details, pose coherence, and aesthetic composition. Second, for $I_{tgt}$ as the edited result, we evaluate how well it follows the instruction. Third, we measure non-edited consistency, requiring strict preservation of identity-related attributes, as well as consistency in style and background (not applied to professional categories). Any pair receiving a score below 4 in any dimension is discarded. In the second stage, to maintain facial identity consistency, we compute face similarity between $I_{src}$ and $I_{tgt}$ using face\_recognition \footnote{https://github.com/ageitgey/face\_recognition}, and remove pairs below a threshold of 0.97. Finally, we obtain 1.04M high-quality data pairs.

\noindent\textbf{Human audit.}
To assess residual errors after filtering, we conducted a stratified human audit of 1,000 quadruplets, covering all six top-level categories and accounting for approximately 0.1\% of HME-1M. Action-label errors, identity inconsistencies, and incorrect editing instructions were observed in 1.8\%, 2.5\%, and 6.6\% of the audited samples, respectively.

\subsection{HumanMotion Bench}
\label{Sec 3.3}

After balanced sampling across scenes and pose characteristics, we select 10k real human images as evaluation candidates. To protect privacy, we replace faces using Gemini 3.0. We then retain images where the face similarity between the replaced and original faces falls between 0.88 and 0.96, as higher values compromise privacy and lower values produce unnatural averaged faces. Following the filtering procedure described in Section~\ref{Sec 3.2}, we obtain a final subset of 1,581 images. Taking each taxonomy action as the target motion, we randomly select a source image from this subset and use Qwen3-VL-8B to generate three editing instructions per instance.

The substantial differences among motion categories pose challenges for accurately evaluating the motion quality of generated images. However, current benchmarks rely simply on "instruction following" to evaluate the quality of action execution , which fails to accurately measure motion completion.
Consequently, we introduce three specialized, fine-grained metrics for each action category in section~\ref{Metrics}, ensuring that the assessment aligns closely with the critical quality dimensions specific to each action type. 


\begin{figure*}[!t]
\centerline{\includegraphics[width=1\columnwidth]{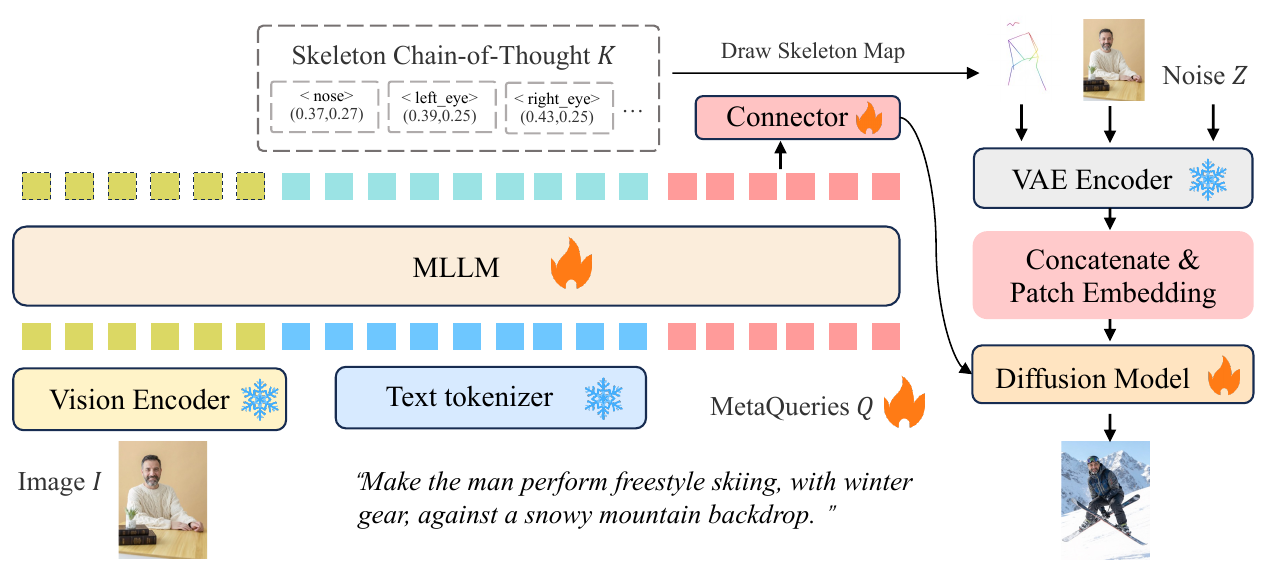}}
\caption{Illustration of our model architecture and the proposed Skeleton Chain-of-Thought (SCoT) framework. An MLLM acts as a pose planner to predict the target skeleton and MetaQuery features, which are provided as conditioning signals to the diffusion model to generate high-quality and strongly controllable images.}
\label{fig3.framework}
\end{figure*}

\section{Method}
\label{others}

\subsection{Overview}
Human motion change is challenged by a semantic--kinematic~\cite{qian2025think} mismatch between high-level instructions and low-level joint dynamics. The single-step mapping paradigm becomes unreliable particularly when the target motion differs significantly from the original motion. Inspired by the Think-Before-Generate paradigm~\cite{qian2025think,kou2026think,jiao2025thinkgen,yeh2026beyond}, we restructure the human motion change task into a two-stage decision process: explicit topological planning followed by reference pose generation. 

The overall architecture of our method is illustrated in Figure~\ref{fig3.framework}. In the first stage, the MLLM leverages chain-of-thought reasoning to predict the target skeleton coordinates as a motion prior. 
In the second stage, the skeleton map and the MetaQueries are jointly fed into the diffusion backbone.
This architecture decouples intent planning from visual generation, effectively aligning instructions with physical kinematics and thereby enhancing instruction fidelity and environmental coherence. 

\subsection{Skeleton Chain-of-Thought}
To construct a precise mapping from multimodal instructions to target motions, we utilize an MLLM $\mathcal{M}$ as an intermediate cognitive buffer.
Specificly, it takes the source image $I$, the editing instruction $T$, and learnable query $\mathbf{Q}_{\text{init}} \in \mathbb{R}^{L \times d}$ as inputs, where $L$ and 
$d$ denote the number and dimension of the queries, respectively, to generate a heterogeneous planning sequence $\mathbf{y}$, formulated as:
\begin{equation}
P(\mathbf{y} \mid I, T) = \prod_{t=1}^{|\mathbf{y}|} P(y_t \mid y_{<t}, I, T),
\end{equation}
where the sequence $\mathbf{y}$ is partitioned into a discrete coordinate sequence $\mathcal{K}$ and MetaQueries $\mathbf{Q} \in \mathbb{R}^{L \times d}$. 
Specifically, the sequence $\mathcal{K} = \{ \langle k_j \rangle (x_j, y_j) \}_{j=1}^N$ adheres to the YOLO~\cite{khanam2024yolov11} keypoint annotation standard, where each element pairs a semantic joint identifier with normalized spatial coordinates (e.g., `<nose>(0.531, 0.226)'). We extract keypoint tuples from $\mathcal{K}$ using the regular expression parser $R(\cdot)$, which are then combined with the predefined skeletal topology connections $T$ and rendered into a binary skeleton map, as
\begin{equation}
M = \text{Draw}(R(\mathcal{K}); T).
\end{equation}
This process translates abstract instructions into concrete spatial geometric priors, effectively mitigating structural drift in limb configurations. Concurrently, $\mathbf{Q}$ encode deep reasoning features from the MLLM regarding global motion trends, high-level scene layout, and appearance consistency, thereby compensating for the contextual information.

\subsection{Semantic and Structural Guidance for Generation}
To enhance motion controllability and improve the visual fidelity of generated images, we propose to integrate implicit semantic guidance with fine-grained structural control for generation. 
Specifically, fine-grained information is encoded from $I$ and $M$ via a VAE encoder to obtain $V_I$ and $V_M$, which are concatenated with the noise and fed as input to the DiT.
The semantic control branch is implemented via MetaQuery features.
In this branch, $Q$ is passed through a trainable connector to obtain $Q^{\prime} \in \mathbb{R}^{L \times c}$, which is then used as a conditioning input to the diffusion model $D_\theta$.

The overall training objective is formulated as a weighted combination of the autoregressive loss $\mathcal{L}_{\text{AR}}$ for keypoint prediction and the flow-matching~\cite{lipman2022flow} loss $\mathcal{L}_{\text{FM}}$ for image generation, as

\begin{equation}
    \mathcal{L}_{\text{total}} = \lambda_{\text{AR}} \mathcal{L}_{\text{AR}} +  \mathcal{L}_{\text{FM}},
\end{equation}
where $\lambda_{\text{AR}}$ denotes the weight of the autoregressive loss. 

In the early stages of training, inaccurate skeleton predictions would serve as erroneous conditions and negatively affect the training of $D_\theta$. Therefore, during training we generate $M$ using ground-truth skeletons, while at inference time we use that from prediction.
Through end-to-end joint optimization, the planner $\mathcal{M}$ not only learns a precise mapping from the instruction to the target skeleton, but also fosters synergy between the implicit representations $\mathbf{Q}$ and the explicit coordinates $\mathcal{K}$. This ensures that the final generated images strictly adhere to the instructions while maintaining high physical plausibility and visual fidelity. 

\section{Experiments}
\subsection{Experimental Setup}
We employ Ling-Mini-2.0~\cite{li2025every} as the MLLM backbone, which is a 16B-parameter model with 1.4B activated parameters, and adopt Z-Image~\cite{cai2025z} as the DiT. The number of MetaQueries is set to $L = 256$. $\lambda_{\text{AR}}$ is set to 0.5.
Using Fully Sharded Data Parallelism (FSDP) for distributed training, we train the model on the human motion dataset for one epoch on 8 NVIDIA H20.

In our experiments, we compare with 10 open-source state-of-the-art image editing models on HumanMotion Bench: Instruct-P2P~\cite{brooks2023instructpix2pix}, MagicBrush~\cite{zhang2023magicbrush}, AnyEdit~\cite{yu2025anyedit}, UltraEdit~\cite{zhao2024ultraedit}, Step1XEdit~\cite{liu2025step1x}, BAGEL~\cite{deng2025emerging}, UniWorld-V1~\cite{lin2025uniworld}, FLUX.2-dev~\cite{flux-2-2025}, MotionEdit~\cite{wan2025motionedit} and Qwen-Image-Edit~\cite{wu2025qwen}.

\begin{figure*}[!t]
\centerline{\includegraphics[width=1\columnwidth]{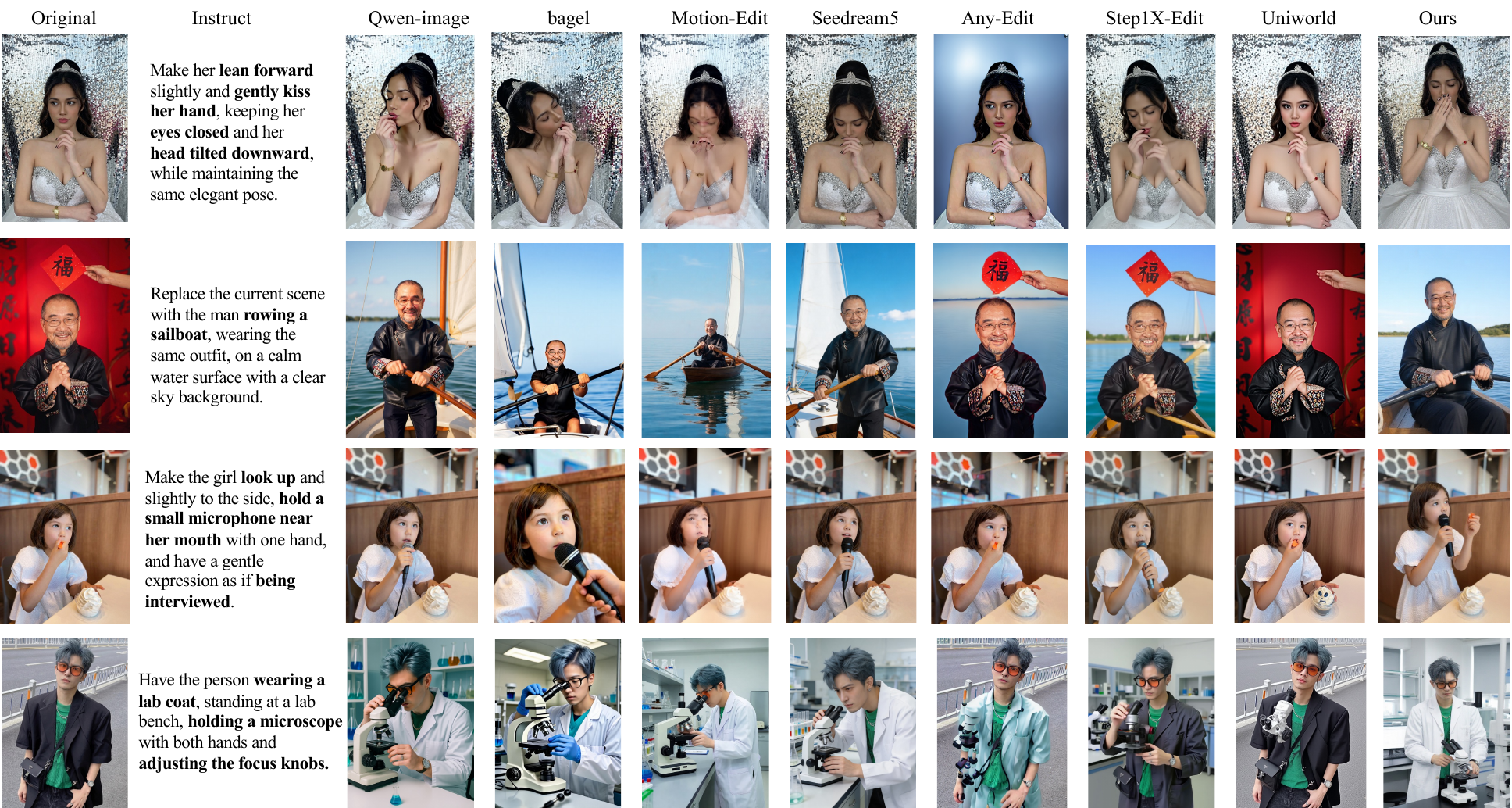}}
\caption{Qualitative comparison of our method with state-of-the-art image editing models on Human Motion-Bench. Our method achieves the best performance in generating the target motion.}
\label{compare}
\end{figure*}

\subsection{Metrics}
\label{Metrics}
Our evaluation protocol comprises three dimensions:

\textbf{Generative Metrics.} Following prior works~\cite{liu2025step1x,wan2025motionedit}, we employ Gemini 3.0 to assess the generation quality of edited images, leveraging its advanced multimodal understanding capabilities and strong alignment with human preferences. The evaluation covers three aspects: (1) Identity Preservation, (2) Instruction Following (Fidelity), and (3) Overall Quality of the Edited Image (Quality). 

\textbf{Pairwise Preference.} Inspired by GEdit-v2~\cite{jiang2026geditbench}, we adopt pairwise comparisons to better reflect human comparative preferences. Specifically, we use Gemini 3.0 to conduct head-to-head evaluations and report the win rate.

\textbf{Fine-grained Metrics by Motion Category.} 
Our fine-grained evaluation metrics (Motion) are defined as follows: (1) Full/Half-Body Editing, focusing on pose naturalness, limb motion fluency, and human-scene harmony; (2) Facial Expression Editing, assessing expression naturalness, emotional accuracy, and facial feature coherence; (3) Gesture Editing, evaluating anatomical hand correctness, gesture semantic clarity, and hand-body coordination; (4) Professional Sports Editing, measuring kinematic rationality, professional proficiency, and equipment-body interaction realism; and (5) Professional Work Editing, examining normative occupational actions, realistic tool interactions, and character-environment consistency. We define scoring criteria for each metric and use Gemini 3.0 to evaluate the generated images. The evaluation standards and prompts are provided in Appendix \ref{bench_appendix}.

\subsection{Experimental Results}
\paragraph{Qualitative Comparison}
Figure~\ref{compare} compares our method with open-source state-of-the-art image editing models on HumanMotion Bench. For subtle and fine-grained editing instructions (rows 1, 3), our SCoT paradigm leverages the understanding capability of MLLMs to parse the instruction and generate the most appropriate motion as conditioning for the diffusion model, enabling stronger instruction-following in the generated motions. For editing instructions involving significant scene changes and more specialized target actions (rows 2, 4), our method produces professional-level motions while preserving identity consistency and achieving natural integration with the scene, yielding results comparable to the closed-source model Seedream5~\cite{seedream2025seedream}.

\begin{figure*}[!t]
\centerline{\includegraphics[width=1\columnwidth]{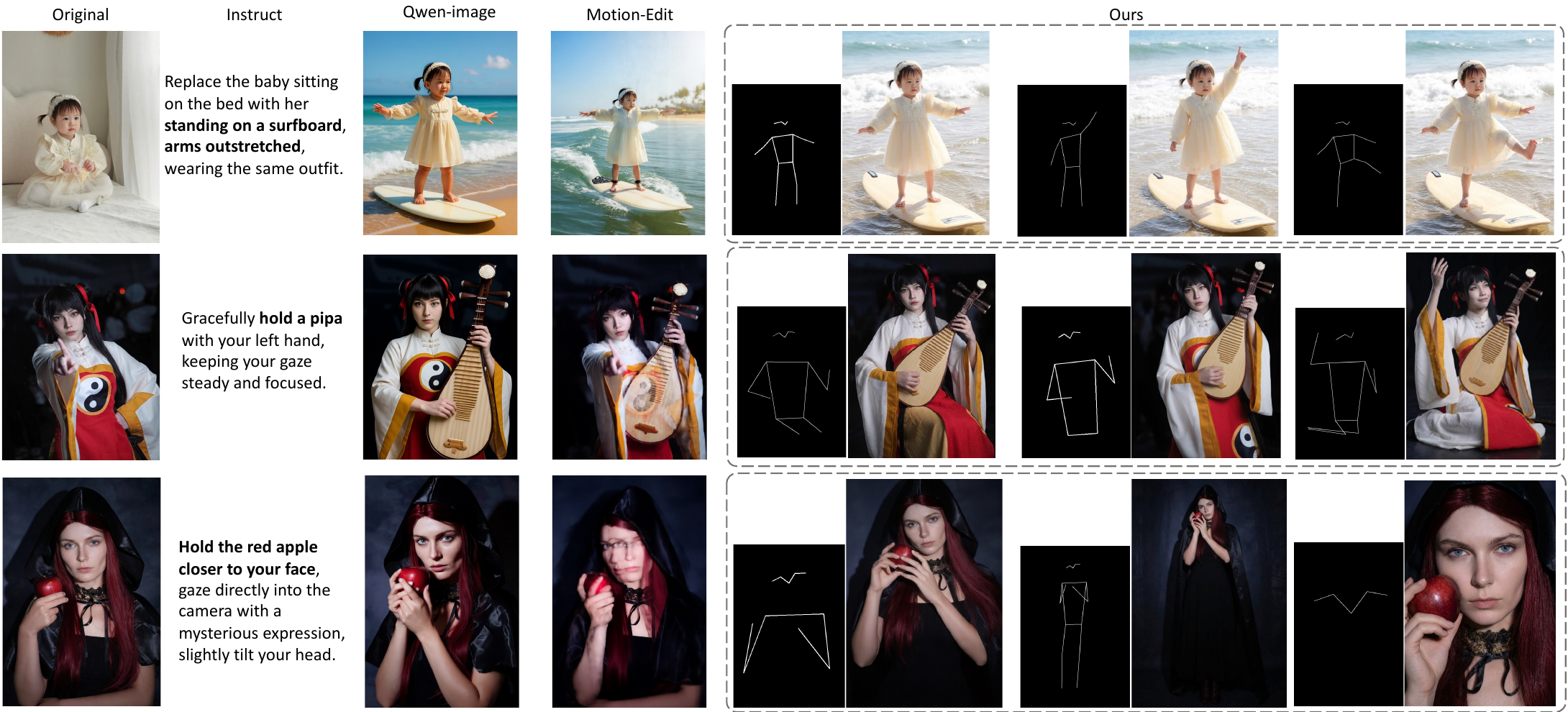}}
\caption{Our method supports user-defined skeleton inputs to enable customized human motion change. The skeleton map provides finer-grained control, including limb angles as well as full-body, half-body, and close-up pose control. }
\label{fig5_control}
\end{figure*}

By jointly leveraging explicit skeleton features and implicit MetaQuery features, our method allows users to additionally specify a reference skeleton during inference. Figure~\ref{fig5_control} illustrates the generation results of our approach. Other state-of-the-art methods, such as Qwen-Image~\cite{wu2025qwen} and MotionEdit \cite{wan2025motionedit}, can only modify poses through natural language instructions, which often fails to satisfy users' needs for fine-grained control. In contrast, the skeleton map provides more precise motion control: users can adjust limb angles by modifying the positions of keypoints (Rows 1--2), and control full-body, half-body, or close-up compositions through the visibility of the skeleton (Row 3).

\paragraph{Quantitative Comparison}
Table~\ref{tab:main_results} reports the quantitative results of our method and other approaches on the HumanMotion Bench. 
Our method achieves the highest overall score, outperforming the second-best model FLUX.2-dev by 0.46.
Benefiting from the strict control of identity-related attributes in HME-1M, our method achieves strong performance in identity preservation (\textbf{ID Preserv.}).
In addition, by using SCoT to establish a precise mapping from user instructions to target actions, our method achieves stronger instruction-following capability (\textbf{Fidelity}).
By incorporating explicit skeleton constraints, our method trades a slight but acceptable quality degradation for enhanced motion controllability. Consequently, its \textbf{Quality} score is only lower than those of Qwen-Image and FLUX.2-dev, while still surpassing all other methods.
Furthermore, the large amount of high-quality real images used as supervision enables the model to generate more natural results when handling specific actions, which is reflected in higher \textbf{Motion} scores. Existing open-source SOTA models achieve relatively low scores on these fine-grained motion quality metrics, highlighting the value of HumanMotion Bench as a new benchmark that provides clear directions for future model improvements.

\paragraph{Alignment with human judgments.}
To validate our automated evaluation, we randomly sampled 2,000 pairwise comparisons across the six motion categories of HumanMotion Bench, stratified by motion-evaluation group. Five expert annotators independently compared outputs from AnyMotion and the evaluated baselines under a blinded protocol, using the same evaluation rubrics. Inter-annotator agreement was 91\%, while agreement between Gemini and human pairwise judgments exceeded 87\%. Human and Gemini evaluations also yielded the same overall ranking of the evaluated models. These results support the alignment of our automated evaluation with human preferences on the assessed subset.

\begin{table}[!t]
\centering
\caption{Performance comparison on the HumanMotion Bench.}
\label{tab:main_results}
\resizebox{\columnwidth}{!}{
\begin{tabular}{lcccccc}
\toprule
\multirow{2}{*}{\textbf{Model}} & \multicolumn{6}{c}{\textbf{HumanMotion Bench}} \\
\cmidrule(lr){2-7}
& \textbf{ID Preserv.} & \textbf{Fidelity} & \textbf{Quality} & \textbf{Motion} & \textbf{Overall} & \textbf{Win Rate} \\
\midrule
Instruct-P2P~\cite{brooks2023instructpix2pix}  & 3.10 & 2.33 & 2.18 & 2.55 & 2.54 & 8.44\%  \\
AnyEdit~\cite{yu2025anyedit} & 4.74 & 1.95 & 2.58 & 3.73 & 3.25 & 12.26\%  \\
MagicBrush~\cite{zhang2023magicbrush} & 5.25 & 3.15 & 2.72 & 2.83 & 3.49 & 15.11\%  \\
UltraEdit~\cite{zhao2024ultraedit} & 1.26 & 2.85 & 2.33 & 2.83 & 2.32 & 7.43\%  \\
UniWorld-V1~\cite{lin2025uniworld} & 5.59 & 4.04 & 6.02 & 6.07 & 5.43 & 26.08\%  \\
Step1X-Edit~\cite{liu2025step1x}  & 8.15 & 7.58 & 6.18 & 4.90 & 6.70 & 64.07\%  \\
BAGEL~\cite{deng2025emerging} & 7.29 & 6.84 & 5.48 & 4.22 & 5.96 & 56.48\%  \\
FLUX.2-dev~\cite{flux-2-2025} & 7.68 & 7.51 & \textbf{7.17} & 5.91 & 7.06 & 84.43\%  \\
MotionEdit~\cite{wan2025motionedit} & 4.55 & 6.61 & 3.89 & 3.60 & 4.66 & 51.33\%  \\
Qwen-Image~\cite{wu2025qwen} & 7.14 & 7.63 & 7.08 & 5.72 & 6.89 & 73.24\%  \\
\midrule
\textbf{AnyMotion (Ours)} & \textbf{8.92} & \textbf{7.87} & 6.89 & \textbf{6.42} & \textbf{7.52} & \textbf{85.09\%} \\

\bottomrule
\end{tabular}%
}
\end{table}

\paragraph{Ablation Study}
To investigate the optimal strategy for incorporating skeleton keypoint features into DiT, we compare our AnyMotion with three variants. The "w/o SCOT" variant denotes the baseline configuration without keypoint coordinate prediction.
The "w/o Skeleton Condition" variant predicts keypoints but lacks a dedicated motion control design.
The "w PoseEncoder" variant employs a lightweight Transformer-based point cloud network to encode skeleton features. We evaluate these configurations in terms of both overall generation quality and average Relative Keypoint Deviation (RKD), and the quantitative results are summarized in Table \ref{tab:ablation_injection}.

Compared with generating MetaQueries alone as conditioning signals, predicting keypoints establishes an explicit mapping from instructions to concrete actions, improving the overall score by 0.49. Due to the inherent misalignment between point-cloud space and pixel space, PoseEncoder further improves performance by 0.77 but still struggles to achieve precise pose control. In contrast, our method enables more accurate skeleton guidance and achieves the best overall performance.

\begin{table}[!t]
  \centering
  \caption{Ablation study on different strategies for encoding skeleton points.}
  \label{tab:ablation_injection}
  \begin{tabular}{lcccccc}
    \toprule
    \textbf{Method} & \textbf{ID Preserv.}$\uparrow$ & \textbf{Fidelity}$\uparrow$ & \textbf{Quality}$\uparrow$ & \textbf{Motion}$\uparrow$ & \textbf{Overall}$\uparrow$ & 
    \textbf{RKD $\downarrow$} \\
    \midrule
    w/o SCOT    & 8.55 & 5.14 & 6.42 & 4.15 & 6.06 & - \\
    w/o Skeleton Concat  & 8.37 & 7.20 & 6.31 & 4.32 & 6.55 & 12.07\%\\
    w PoseEncoder  & 8.62 & 7.86 & \textbf{6.93} & 5.88 & 7.32 & 5.17\%\\
    \textbf{AnyMotion} & \textbf{8.92} & \textbf{7.87} & 6.89 & \textbf{6.42} & \textbf{7.52} & \textbf{1.43\%}\\
    \bottomrule
  \end{tabular}
\end{table}

\section{Discussion}
We introduce AnyMotion, a novel open-world paradigm that enables highly controllable, cross-scene motion synthesis. We construct HME-1M, a large-scale dataset comprising 1.04 million rigorously curated editing quadruples across 527 fine-grained motion categories, alongside a balanced sampling and quality control pipeline. Concurrently, we establish HumanMotion Bench, the first benchmark to provide category-specific, fine-grained evaluation protocols for human motion change. Furthermore, we propose the SCoT framework, which decouples high-level intent reasoning from pixel-level generation. By leveraging an MLLM as a cognitive planner to predict explicit target skeletons and implicit MetaQueries, SCoT effectively bridges the semantic--kinematic gap and supports precise, user-defined pose control. Experiments show that AnyMotion achieves accurate human motion editing across a variety of scenarios.

\paragraph{Limitations and Broader Impact}
Although our method achieves precise control over human motion, it is currently limited to the image level and cannot yet generate continuous motion edits at the video level.
AnyMotion can significantly lower the barrier to human-centric content creation and provide a new benchmark for structured reasoning and controllable generation with multimodal large models. However, its high fidelity and strong controllability also introduce potential risks of misuse, as the technology could be exploited to produce deepfake content. Therefore, it should be accompanied by human oversight and fairness evaluation to ensure safe and controlled use.


\bibliographystyle{neurips_2026}
\bibliography{main}

\newpage
\appendix


\section{Additional Results}

\begin{figure*}[h]
\centerline{\includegraphics[width=1\columnwidth]{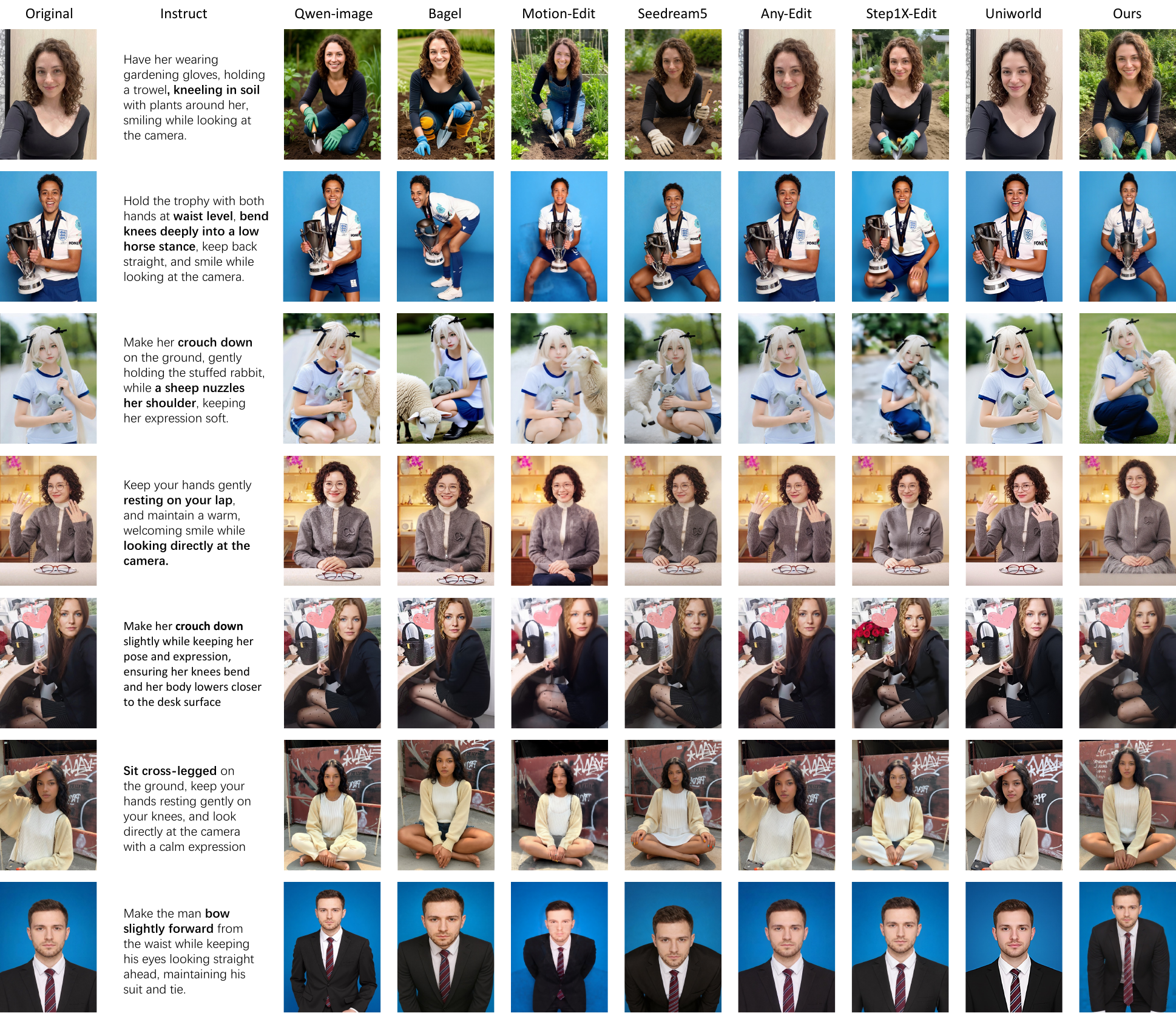}}
\caption{Qualitative comparison of our method with state-of-the-art image editing models on HumanMotion Bench.}
\label{supp1}
\end{figure*}

\begin{figure*}[h]
\centerline{\includegraphics[width=1\columnwidth]{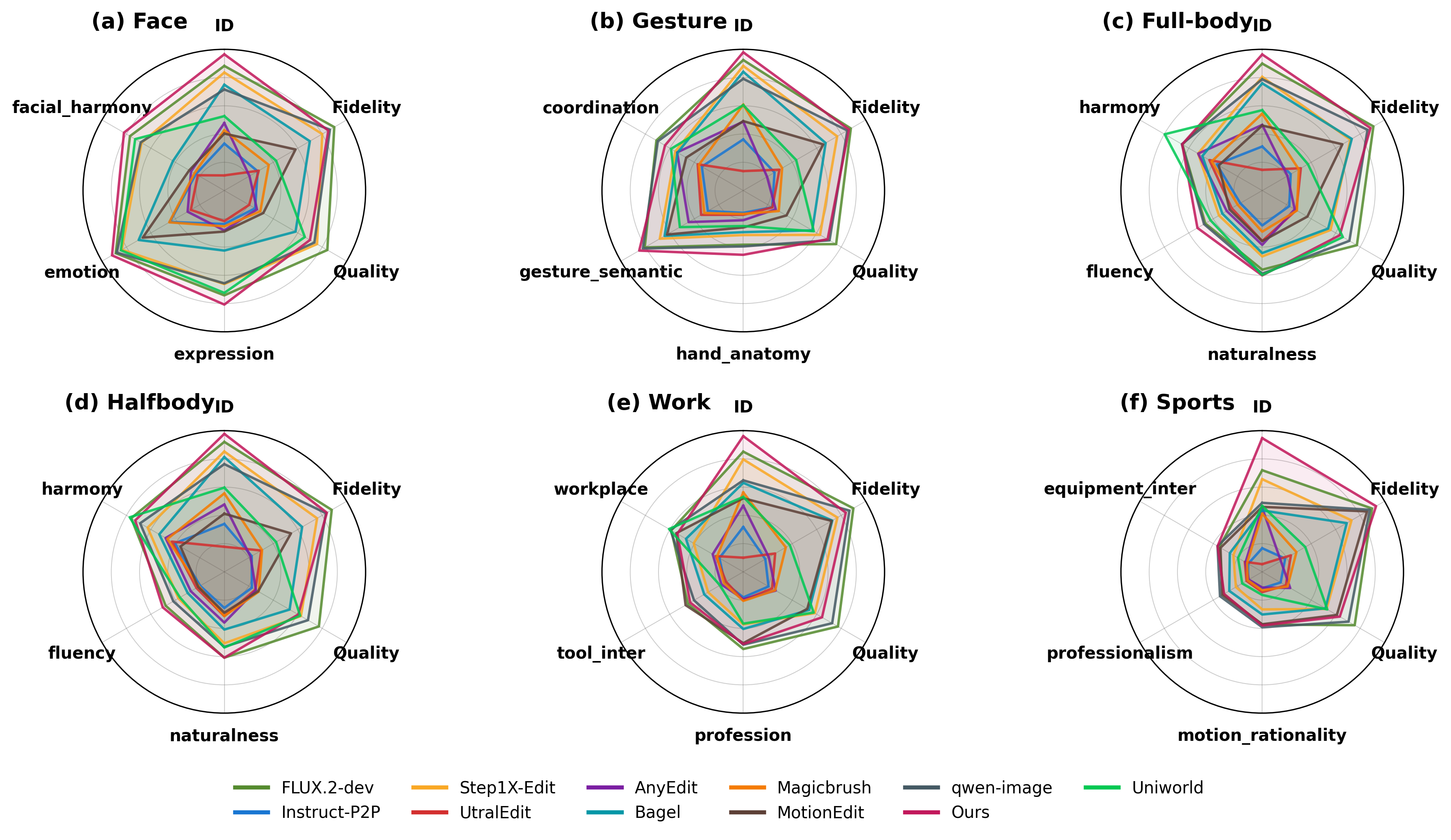}}
\caption{Detailed results of motion-specific metrics on HumanMotion Bench.}
\label{leida}
\end{figure*}

In Figure~\ref{supp1}, we present additional results of our method and other state-of-the-art image editing models on HumanMotion Bench. Our method achieves strong performance in instruction following, pose coordination, and target motion completion.

Figure~\ref{leida} illustrates the fine-grained evaluation metrics we propose for different categories of human actions. Although existing state-of-the-art methods achieve promising results in facial and full-body editing, motion changes in professional work and sports scenarios remain insufficiently addressed. Therefore, our HumanMotion Bench provides a more targeted evaluation framework and highlights directions for future improvements.

\clearpage
\section{Prompts for HME-1M Pipeline}

\begin{figure*}[h]
\renewcommand{\thefigure}{S\arabic{figure}} 
  \centering
\begin{tcolorbox}[colback=gray!5!white,colframe=gray!75!black,title=Prompt for Generate Source Image,top=0pt,bottom=0pt]
\begin{lstlisting}[
    basicstyle=\ttfamily\scriptsize,
    breaklines=true,  % 允许自动换行
    breakatwhitespace=true,
    frame=none,
    abovecaptionskip=5pt, 
]
Generate an editing instruction based on the input Image A to guide another model to produce a new image B with a different human action.

The action of the person in Image A is: {action}
The editing instruction should meet the following requirements:
1. The instruction should focus on changing the person's action.
2. The target action in the instruction should be **significantly different** from the action in Image A. For example, if the person in Image A has an angry expression, the instruction can ask to change it to a smile; if the person in Image A is running, the instruction can ask to change it to walking.
3. The tone should sound natural, simulating how a user would give an editing request.

Please output only the instruction.
\end{lstlisting}
\end{tcolorbox}
\label{fig:prompt-source-image}
\end{figure*}

\begin{figure*}[h]
\renewcommand{\thefigure}{S\arabic{figure}} 
  \centering
\begin{tcolorbox}[colback=gray!5!white,colframe=gray!75!black,title=Prompt for Quality control,top=0pt,bottom=0pt]
\begin{lstlisting}[
    basicstyle=\ttfamily\scriptsize,
    breaklines=true,  % 允许自动换行
    breakatwhitespace=true,
    frame=none,
    abovecaptionskip=5pt, 
]
You are an expert in image editing quality evaluation.

Given Image 1 (the original image), an editing instruction, and Image 2 (the edited image), please evaluate the overall quality of this image pair.

The editing instruction is: {instruction}

Please rate the following aspects on a scale from 1 to 5 (5 is the highest and 1 is the lowest):

1. quality_A1: How is the overall quality of Image A? (Consider body kinematics, aesthetic composition, and the proportional coordination of the human body.)
2. quality_A2: Is the human figure in Image A normal? (Focus on the number of hands and limbs, and whether the body follows physical and motion constraints.)
3. quality_AB: How consistent are the faces between Image A and Image B?
4. quality_B: As the edited result, how well does Image B follow the editing instruction?

Please output the scores in JSON format, with the keys: quality_A1, quality_A2, quality_AB, quality_B.
\end{lstlisting}
\end{tcolorbox}
\label{fig:prompt-quality-control}
\end{figure*}

\clearpage
\section{Criterion and Prompts for HumanMotion Bench}
\label{bench_appendix}

\begin{table}[h]
\centering
\small
\caption{Evaluation metrics for portrait motion-change editing tasks. Universal metrics apply across all domains, while category-specific metrics address distinct editing requirements. Scores range from 0 to 10, with $-1$ indicating non-applicability.}
\label{tab:evaluation_metrics}
\renewcommand{\arraystretch}{1.35}
\setlength{\tabcolsep}{4pt} 
\begin{tabularx}{\linewidth}{@{} >{\centering\arraybackslash}p{2.0cm} >{\raggedright\arraybackslash}p{2.8cm} X @{}}
\toprule
\textbf{Category} & \textbf{Metric} & \textbf{Concise Description} \\
\midrule
\multirow{3}{*}{\textbf{Universal}} 
    & id consistency & Preserves identity-defining facial features, hairstyle, and markers for unambiguous post-edit recognition. \\
    & instruction adherence & Faithfully executes specified motion/expression changes without introducing extraneous modifications. \\
    & overall quality & Delivers sharp, artifact-free imagery with natural lighting and coherent background integration. \\
\midrule
\multirow{3}{*}{\makecell[c]{Full/Half-body\\}} 
    & pose naturalness & Renders spontaneous, everyday postures devoid of artificial staging artifacts. \\
    & motion fluency & Ensures biomechanically smooth transitions across sequential body joints. \\
    & scene person harmony & Aligns subject pose with environmental semantics, lighting, and perspective geometry. \\
\midrule
\multirow{3}{*}{\makecell[c]{Facial\\Expression}} 
    & expression naturalness & Generates anatomically plausible facial muscle dynamics with organic emotional transitions. \\
    & emotion accuracy & Precisely conveys target affective states with appropriate intensity and contextual nuance. \\
    & facial harmony & Coordinates synchronized dynamics across all facial regions for unified emotional expression. \\
\midrule
\multirow{3}{*}{\makecell[c]{Gesture\\Editing}} 
    & hand anatomy correctness & Renders biomechanically plausible finger joints, proportions, and palm perspective. \\
    & gesture semantic clarity & Produces culturally unambiguous hand signs aligned with user intent. \\
    & hand body coordination & Integrates gesture dynamics with posture, gaze, and expression for behavioral coherence. \\
\midrule
\multirow{3}{*}{\makecell[c]{Professional\\Sports}} 
    & motion dynamics rationality & Models sport-specific kinematics with accurate force chains and temporal sequencing. \\
    & overall professionalism & Achieves elite-level athletic execution quality, power expression, and movement completion. \\
    & equipment interaction realism & Simulates physically plausible gear-body contact, deformation, and light interaction. \\
\midrule
\multirow{3}{*}{\makecell[c]{Workplace\\Portrait}} 
    & professional norm compliance & Depicts task execution conforming to occupational standards and industry conventions. \\
    & tool interaction realism & Represents logically consistent manipulation and visual feedback with work instruments. \\
    & workplace atmosphere consistency & Harmonizes subject engagement with office environment lighting and compositional mood. \\
\bottomrule
\end{tabularx}
\end{table}

\begin{figure*}[h]
\renewcommand{\thefigure}{S\arabic{figure}} 
  \centering
\begin{tcolorbox}[colback=gray!5!white,colframe=gray!75!black,title=Prompt for Pairwise Preference,top=0pt,bottom=0pt]
\begin{lstlisting}[
    basicstyle=\ttfamily\scriptsize,
    breaklines=true,  % 允许自动换行
    breakatwhitespace=true,
    frame=none,
    abovecaptionskip=5pt, 
]
You are an expert evaluator for motion image editing tasks.

**Edit Instruction**: "{safe_instruct}"

You will see an original image and TWO edited images (Edit A and Edit B).

Please compare Edit A and Edit B on the following criteria:
1. **Fidelity**: Which better executes the motion instruction?
2. **Preservation**: Which better preserves personal identity, background, and style?
3. **Coherence**: Which has more natural and physically plausible motion?

**Output Format** (JSON only):
{{
    "winner": "A" or "B" or "tie",
}}

Be objective and choose the better edit. If both are equally good/bad, choose "tie"."""


\end{lstlisting}
\end{tcolorbox}
\label{fig:prompt-pairwise-preference}
\end{figure*}

\begin{figure*}[h]
\renewcommand{\thefigure}{S\arabic{figure}} 
  \centering
\begin{tcolorbox}[colback=gray!5!white,colframe=gray!75!black,title=Prompt for Generative Metrics,top=0pt,bottom=0pt]
\begin{lstlisting}[
    basicstyle=\ttfamily\scriptsize,
    breaklines=true,  % 允许自动换行
    breakatwhitespace=true,
    frame=none,
    abovecaptionskip=5pt, 
]
You are a professional image quality evaluation expert. Please conduct a multi-dimensional quality assessment of the following portrait motion-change editing result.

[Input]
- Original portrait image  
- Editing instruction: {INSTRUCTION}  
- Edited/generated image  

[Evaluation Dimensions and Scoring Criteria] (Each dimension is scored out of 10. Higher scores indicate better quality.)

1. Identity Preservation (ID Consistency)  
- 10: Facial features, hairstyle, skin tone, and distinctive attributes (e.g., moles, glasses, tattoos) are perfectly consistent; the identity is unambiguous.  
- 7~9: Core identity features are well preserved; minor differences do not affect identity recognition.  
- 4~6: Some features change, but the person is still recognizable as the same individual.  
- 1~3: Facial structure or key features change significantly, making identity recognition difficult.  
- 0: Completely unrecognizable as the same person.

2. Instruction Adherence  
- 10: The motion instruction is executed precisely; pose, expression, and body changes fully match expectations with no unnecessary modifications.  
- 7~9: The main action requirements are satisfied; minor deviations in details do not affect the overall result.  
- 4~6: The instruction is only partially followed; the motion shows noticeable deviations or misses key elements.  
- 1~3: Only weakly reflects the intent of the instruction; the main motion does not match the requirement.  
- 0: The editing instruction is completely ignored.

3. Overall Image Quality of the Edited Result  
- 10: The image is clear and sharp, lighting is natural, and there are no artifacts, distortions, or blur; the background and subject are well integrated.  
- 7~9: Overall visual quality is good, with minor imperfections that do not affect usability.  
- 4~6: Noticeable noise, edge artifacts, or inconsistent lighting exist, but the main subject remains acceptable.  
- 1~3: Poor image quality with severe artifacts, blur, or distortion affecting visual perception.  
- 0: The image is severely corrupted and unusable.

[Scoring Requirements]  
- Please assign independent scores for each dimension based on professional visual judgment.  
- Scores range from 0 to 10 and may include one decimal place (e.g., 8.5). If a dimension is not applicable, output -1.  
- Output only the result in JSON format, without any explanation, analysis, or additional text.

[Output Format] (Strictly follow this format and return only the JSON)

{
  "id_consistency": <score>,
  "instruction_adherence": <score>,
  "overall_quality": <score>
}
\end{lstlisting}
\end{tcolorbox}
\label{fig:prompt-generative-metrics}
\end{figure*}

\begin{figure*}[h]
\renewcommand{\thefigure}{S\arabic{figure}} 
  \centering
\begin{tcolorbox}[colback=gray!5!white,colframe=gray!75!black,title=Prompt for Evaluation of Facial Expression Editing,top=0pt,bottom=0pt]
\begin{lstlisting}[
    basicstyle=\ttfamily\scriptsize,
    breaklines=true,  % 允许自动换行
    breakatwhitespace=true,
    frame=none,
    abovecaptionskip=5pt, 
]
You are an expert in facial expression editing quality evaluation. Please evaluate the generated image only for facial expression editing, using the following three fine-grained metrics.

[Input]

Original portrait image
Editing instruction: {INSTRUCTION}
Edited/generated image
[Evaluation Metrics] (Each metric ranges from 1-10. If the metric is not relevant to the current editing task, output -1.)

expression_naturalness (Expression Naturalness)
10: Facial muscle movements fully follow anatomical principles; the expression transition is natural with no stiffness.
7~9: Overall natural; only minor stiffness in small details that does not affect visual perception.
4~6: Noticeable stiffness or distortion exists, but the main expression is still recognizable.
1~3: The expression is severely distorted; facial muscle movements violate physiological principles.
-1: The current editing task does not involve expression changes (e.g., only pose editing).
emotion_accuracy (Emotion Expression Accuracy)
10: The generated expression perfectly matches the target emotion (e.g., happiness, anger, sadness, surprise); composite emotions are expressed precisely.
7~9: The primary emotion is correct, with minor deviations in secondary emotional details.
4~6: The emotional direction is correct, but the intensity or mixture is inaccurate.
1~3: The emotional expression significantly deviates from the instruction or becomes ambiguous.
-1: The instruction does not specify a target emotion.
facial_harmony (Facial Feature Harmony)
10: The dynamic coordination among eyes, eyebrows, nose, mouth, and cheeks is natural and consistent with real emotional expression.
7~9: Facial features are well coordinated, with only one minor inconsistency.
4~6: Some facial features change asynchronously, with local over-adjustment.
1~3: Facial dynamics are fragmented, producing a "collage-like" or contradictory expression.
-1: The editing task does not involve changes in facial feature dynamics.
[Output Requirements]

Output only JSON, without any explanation, analysis, markdown, or extra text.
Strictly use the following key names.
[Output Format]
{
"expression_naturalness": ,
"emotion_accuracy": ,
"facial_harmony":
}
\end{lstlisting}
\end{tcolorbox}
\label{fig:prompt-facial-expression}
\end{figure*}

\begin{figure*}[h]
\renewcommand{\thefigure}{S\arabic{figure}} 
  \centering
\begin{tcolorbox}[colback=gray!5!white,colframe=gray!75!black,title=Prompt for Evaluation of Body Editing,top=0pt,bottom=0pt]
\begin{lstlisting}[
    basicstyle=\ttfamily\scriptsize,
    breaklines=true,  % 允许自动换行
    breakatwhitespace=true,
    frame=none,
    abovecaptionskip=5pt, 
]
You are an expert in everyday portrait editing quality evaluation. Please evaluate the generated image **only for full-body or half-body everyday photo editing tasks**, using the following three fine-grained metrics.

[Evaluation Metrics] (Each metric ranges from 1-10. If the metric is not relevant to the current editing task, output -1.)

1. pose_naturalness (Naturalness of Everyday Pose)  
- 10: The pose looks like a genuine candid capture, fully consistent with natural daily behavior and showing no signs of staged posing.  
- 7~9: Overall natural; slight signs of intentional posing may exist but do not affect the everyday feeling.  
- 4~6: Noticeable stiffness or staged appearance exists, but the pose itself remains reasonable.  
- 1~3: The action appears exaggerated or distorted and does not resemble a realistic everyday scenario.  
- -1: The editing task does not involve pose or action changes.

2. motion_fluency (Motion Fluency of Limbs)  
- 10: Transitions across head-shoulder-hip-leg joints are smooth and coherent; the motion has a complete and logical flow with no discontinuities.  
- 7~9: Generally fluent; only one joint transition appears slightly stiff.  
- 4~6: Noticeable joint jumps or pose discontinuities exist, but the overall motion remains coherent.  
- 1~3: Limb connections appear twisted or broken, and the motion logic is chaotic.  
- -1: The editing task does not involve multi-joint coordinated motion.

3. scene_person_harmony (Scene-Person Harmony)  
- 10: The person's motion is fully consistent with the background in terms of scene semantics, lighting, and perspective.  
- 7~9: Good integration overall; minor inconsistencies in lighting or scale may exist.  
- 4~6: Slight separation between the person and the scene is noticeable but still acceptable.  
- 1~3: The person appears pasted onto the background, with severely distorted spatial relationships.  
- -1: The editing task does not involve background or scene elements.

[Output Requirements]  
- Output **only JSON**, without any explanation, analysis, markdown, or additional text.  
- Scores can be integers or one decimal place, within the range: -1, 1, 2, ..., 10.  
- Strictly use the following key names.

[Output Format]  
{
  "pose_naturalness": <score>,
  "motion_fluency": <score>,
  "scene_person_harmony": <score>
}
\end{lstlisting}
\end{tcolorbox}
\label{fig:prompt-body-editing}
\end{figure*}

\begin{figure*}[h]
\renewcommand{\thefigure}{S\arabic{figure}} 
  \centering
\begin{tcolorbox}[colback=gray!5!white,colframe=gray!75!black,title=Prompt for Evaluation of Gesture Editing,top=0pt,bottom=0pt]
\begin{lstlisting}[
    basicstyle=\ttfamily\scriptsize,
    breaklines=true,  % 允许自动换行
    breakatwhitespace=true,
    frame=none,
    abovecaptionskip=5pt, 
]
You are an expert in gesture editing quality evaluation. Please evaluate the generated image **only for gesture editing tasks**, using the following three fine-grained metrics.

[Evaluation Metrics] (Each metric ranges from 1-10. If the metric is not relevant to the current editing task, output -1.)

1. hand_anatomy_correctness (Correctness of Hand Anatomy)  
- 10: Finger joint angles, finger segment proportions, and palm perspective fully conform to human ergonomics.  
- 7~9: The structure is mostly correct; minor proportional deviations do not affect recognition.  
- 4~6: One or two joints show distortion or proportional errors, but the main gesture remains identifiable.  
- 1~3: Severe structural errors in the hand, such as extra fingers, reversed joints, fused fingers, or other artifacts.  
- -1: The editing task does not involve hand or gesture changes.

2. gesture_semantic_clarity (Semantic Clarity of the Gesture)  
- 10: The gesture meaning is clear and unambiguous, consistent with the intended cultural context and the instruction.  
- 7~9: The main meaning is clear; minor ambiguities exist but do not affect understanding.  
- 4~6: The gesture is somewhat ambiguous and requires contextual interpretation.  
- 1~3: The gesture meaning contradicts the instruction or leads to cultural misinterpretation.  
- -1: The instruction does not specify a specific gesture semantic target.

3. hand_body_coordination (Hand-Body Coordination)  
- 10: The gesture is dynamically consistent with body posture, gaze, and facial expression, forming a natural behavioral chain.  
- 7~9: Good coordination overall; only minor linkage deviations.  
- 4~6: Slight disconnection between the gesture and other body parts.  
- 1~3: The gesture appears isolated or abrupt and conflicts with the overall posture.  
- -1: The editing task does not involve coordination with full-body posture.

[Output Requirements]  
- Output **only JSON**, without any explanation, analysis, markdown, or additional text.  
- Scores can be integers or one decimal place, within the range: -1, 1, 2, ..., 10.  
- Strictly use the following key names.

[Output Format]  
{
  "hand_anatomy_correctness": <score>,
  "gesture_semantic_clarity": <score>,
  "hand_body_coordination": <score>
}
\end{lstlisting}
\end{tcolorbox}
\label{fig:prompt-gesture-editing}
\end{figure*}

\begin{figure*}[h]
\renewcommand{\thefigure}{S\arabic{figure}} 
  \centering
\begin{tcolorbox}[colback=gray!5!white,colframe=gray!75!black,title=Prompt for Evaluation of Sports,top=0pt,bottom=0pt]
\begin{lstlisting}[
    basicstyle=\ttfamily\scriptsize,
    breaklines=true,  % 允许自动换行
    breakatwhitespace=true,
    frame=none,
    abovecaptionskip=5pt, 
]
You are a professional sports motion editing quality evaluation expert. Please evaluate the generated image **only for professional sports editing tasks**, using the following three fine-grained metrics.

[Evaluation Metrics] (Each metric ranges from 1-10. If the metric is not relevant to the current editing task, output -1.)

1. motion_dynamics_rationality (Rationality of Motion Dynamics)  
- 10: The motion fully conforms to the technical standards of the sport; the force chain, center of mass, and timing are precise.  
- 7~9: The main movement is reasonable, with only minor deviations in secondary details.  
- 4~6: Noticeable technical errors exist, but the type of sport motion remains recognizable.  
- 1~3: The motion violates the principles of sports biomechanics, showing unnatural or "impossible" postures.  
- -1: The editing task does not involve professional sports actions.

2. overall_professionalism (Overall Professionalism of the Motion)  
- 10: The rhythm, power, and completeness of the motion reach a professional athlete level, with strong dynamic tension.  
- 7~9: The motion demonstrates good professionalism, with only minor deviations from competitive standards.  
- 4~6: The motion has recognizable sports characteristics but appears amateurish and lacks professional details.  
- 1~3: The motion is loose and weak, lacking the characteristics of professional sports performance.  
- -1: The instruction does not require demonstrating a professional sports level.

3. equipment_interaction_realism (Realism of Equipment-Body Interaction)  
- 10: The contact relationships between equipment/clothing and the body, deformation feedback, and lighting/shadow interactions are fully physically consistent.  
- 7~9: The interaction is mostly realistic, with only minor issues in deformation or lighting.  
- 4~6: Noticeable clipping, floating, or incorrect deformation direction exists, but the overall result remains acceptable.  
- 1~3: The relationship between equipment and body is severely distorted, breaking the realism of the motion.  
- -1: The editing task does not involve interaction with sports equipment.

[Output Requirements]  
- Output **only JSON**, without any explanation, analysis, markdown, or additional text.  
- Scores can be integers or one decimal place, within the range: -1, 1, 2, ..., 10.  
- Strictly use the following key names.

[Output Format]  
{
  "motion_dynamics_rationality": <score>,
  "overall_professionalism": <score>,
  "equipment_interaction_realism": <score>
}
\end{lstlisting}
\end{tcolorbox}
\label{fig:prompt-sports-editing}
\end{figure*}

\begin{figure*}[h]
\renewcommand{\thefigure}{S\arabic{figure}} 
  \centering
\begin{tcolorbox}[colback=gray!5!white,colframe=gray!75!black,title=Prompt for Evaluation of Work Actions,top=0pt,bottom=0pt]
\begin{lstlisting}[
    basicstyle=\ttfamily\scriptsize,
    breaklines=true,  % 允许自动换行
    breakatwhitespace=true,
    frame=none,
    abovecaptionskip=5pt, 
]
You are an expert in workplace portrait editing quality evaluation. Please evaluate the generated image **only for professional work editing tasks**, using the following three fine-grained metrics.

[Evaluation Metrics] (Each metric ranges from 1-10. If the metric is not relevant to the current editing task, output -1.)

1. professional_norm_compliance (Compliance with Professional Action Norms)  
- 10: The posture and operations fully follow the standard operating procedures (SOP) and industry conventions of the profession; professionalism is excellent.  
- 7~9: The main actions follow professional norms, with only minor deviations from standard procedures.  
- 4~6: Noticeable professional action errors exist, but the occupational role is still recognizable.  
- 1~3: The actions seriously violate professional norms, creating an unprofessional or awkward impression.  
- -1: The editing task does not involve profession-specific actions.

2. tool_interaction_realism (Realism of Work Tool Interaction)  
- 10: Interactions with computers, tools, documents, or other work items are fully realistic in terms of logic, contact relationships, and lighting feedback.  
- 7~9: The interaction is mostly realistic, with only minor flaws in operational details.  
- 4~6: Visible clipping, floating objects, or incorrect operational logic exist, but the main interaction remains recognizable.  
- 1~3: The relationship between tools and the person is severely distorted, undermining the credibility of the work scene.  
- -1: The editing task does not involve interaction with work tools.

3. workplace_atmosphere_consistency (Consistency of Workplace Atmosphere)  
- 10: The person's state (e.g., focusing, communicating, presenting) is highly consistent with the office environment in lighting, composition, and color tone.  
- 7~9: The atmosphere is well coordinated, with only slight deviations in color tone or depth-of-field.  
- 4~6: A mild separation exists between the person's state and the scene, but the overall workplace feeling remains acceptable.  
- 1~3: The person's emotion or posture strongly conflicts with the office environment, resulting in a chaotic atmosphere.  
- -1: The editing task does not involve workplace environment or atmosphere.

[Output Requirements]  
- Output **only JSON**, without any explanation, analysis, markdown, or additional text.  
- Scores can be integers or one decimal place, within the range: -1, 1, 2, ..., 10.  
- Strictly use the following key names.

[Output Format]  
{
  "professional_norm_compliance": <score>,
  "tool_interaction_realism": <score>,
  "workplace_atmosphere_consistency": <score>
}
\end{lstlisting}
\end{tcolorbox}
\label{fig:prompt-work-editing}
\end{figure*}

\clearpage
\section{Label Taxonomy}
In this section, we present the third-level labels and all corresponding fourth-level labels in our dataset.

Full Body - Interactive Actions: hug, support, assist, lift up, carry on the back, bow, play, snuggle, take a photo together, kiss, talk.

Full Body - Locomotor Movements: walk, catwalk, run, run backward, crawl, jump, jog, stride, tiptoe, pace, hop, go up stairs, go down stairs, climb.

Full Body - Pose: lean, sit down, stand against wall, stand with arms crossed, stand with hands on hips, stand, lie prone, sit with knees hugged, squat, lie down, sit cross-legged, put hands on head, kneel, sleep, sit with legs outstretched, bend over, stretch, stand on one leg, squat with knees hugged, lie on side, crawl low, lie on back, stand on tiptoe, lunge, fall down, dodge, horse stance, pose, put hands in pockets, cross hands, hold up, put hands behind back, hold up with one hand, look back, handstand, balance object on head, raise hand, lift skirt, hold foot, carry object on head, observe, show muscle, put hand in pocket and hold object, step on, drape, kick leg, swing, turn around, hold flower in mouth and look at camera, wrap in blanket.

Half Body - Interactive Actions: place both hands under chin, touch hair, touch chest, touch another person's arm, touch back of neck, wave, place hand on table, make inviting gesture, cover mouth and nose, hug, place hand on another person's arm, push another person's shoulder, receive object, cross arms in front of chest, press palms together, place hand on knee, make stop gesture, make shushing gesture, place hand on chair back, adjust glasses, hold another person's wrist, pull hem, pull sleeve, touch face, place arm on shoulder, touch head, touch lips, touch chin, touch ear, touch tongue, touch belly, place hand on head, touch arm, tie a tie, touch body, listen, observe, reach out, raise both hands and touch, place one hand in front of body, place hand, place right hand on collar, swing hand, pinch cheek, place hand on face and tilt head, adjust clothes, touch eyes, place hand on branch, touch forehead, hand interaction, touch ear, touch nose, wipe sweat, drink water.

Half Body - Posture Adjustment: turn head, lean forward, lower head, raise head, lean sideways, shrug shoulders, hunch back, lean backward, sit upright, stretch neck, raise hand, cross hands in front of body, put hands in pocket, put hands behind back, extend arm

Half Body - Emotional Expression: cross arms in front of chest (defensive), pat forehead (annoyed), spread both hands (helpless), clasp hands tightly (anxious), cover face (ashamed), put hands on hips (angry), put hands on hips (confident), cover face and cry, bite finger (nervous), cover ears with both hands (refuse to listen), twirl hair with finger (thinking), rub hands repeatedly (nervous), frown and stare (focused), frown and stare (displeased), raise chin slightly (arrogant), lower head and stay silent (ashamed), put hands on head (frustrated), hold fists in front of chest (prayer-like anxiety), hug oneself (uneasy), sigh with dropping shoulders, bite lip (hesitant), turn mouth corners down (disappointed), tap fingers on table (impatient), grab hair (irritated), pound chest (regretful), pound chest (emphatic), shake head and sigh, avoid eye contact (lower head), avoid eye contact (turn head),close eyes tightly (resistant).

Gesture - Fine Hand Movements: apply ointment, pinch, pluck strings, play the piano, play the flute, play the trumpet, paint, use tweezers, write with a Chinese brush, trim nails, type, fold paper, tighten screw, arrange flowers, use mouse, comb hair, thread needle, button clothes, weave, turn pages, untie shoelace, carve, groom, play the violin, play the guitar, play with fingers, make craft, play the bass, play the cello, brush teeth, medical care, cut hair, snap fingers, bandage, apply face mask.

Gesture - Communicative Gestures: make peace sign, cover face, press palms together, make heart gesture, cover mouth, point at person, give thumbs up, place index finger on lips, make fist, cup hands in salute, make OK sign, make camera gesture, raise middle finger, make phone gesture, spread both hands, raise hand to ask question, raise both hands and wave, make writing gesture, raise hands in surrender, bow with hands clasped,  wave goodbye, make victory sign, make X sign, pray, point, raise hand to signal, make hand gesture, salute, make claw gesture, make gesture near cheek, raise index finger, clap, blow kiss, touch index fingers together, raise glass, form hand seal, make finger gun, make rock sign, make glasses gesture, reach out, make triangle gesture, make bunny ears, make L sign, give thumbs down, raise hand, make peacock gesture, make orchid finger gesture.

Gesture - Operational Gestures: hold object, show object, hold umbrella, read book, write, draw, adjust watch, adjust headphones, pick up food, hold cup, spin prayer wheel, pour liquid, look at phone, make phone call, stir, grab, smoke, press, look in mirror, hold steering wheel, lift up, wear helmet, rub, use magnifying glass, clench fist, shave, tap, play chess or cards, turn palm over, take a selfie, adjust clothes, eat, drink, take photo, hold hat, drink coke, arrange object, lift skirt hem, play, drink wine, use electronic device, hold object in arms, raise glass, clink glasses, cook, open object, take pose, clean, open door, play with toy, play game, use weapon, splash water, spray, look at watch, handle object, wear accessory, adjust accessory, lift curtain, lift veil, adjust mask, touch face with object, set off confetti, throw, drink sprite, brush teeth, listen to music, wear glasses, scatter object, light cigarette, wear gloves.

Face - Mouth Motions: stick out tongue, chew, blow, bite, bite lip, yawn, lick lips, roll tongue, make tut sound, suck, drink through straw, blow bubble, chew gum, mumble, open mouth and breathe deeply, tear package with teeth, hold object in mouth,  pout, speak, open mouth, lick, shout, press lips together, sing, curl lip.

Face - Head Motions: tilt head left, lower head, raise head, shake head, nod, lean head forward.

Face - Eye Motions: stare, blink, wink, squint sideways, open eyes wide, half-open eyes (sleepy), close eyes tightly, raise eyebrows, narrow eyes, move eyes up and down, move eyes side to side, focus eyes on near object, focus eyes on distant object, show nystagmus (small eye tremor), twitch eyelid, roll eyes, close eyes.

Face - Facial Expressions: smile, expressionless, pout angrily, laugh, open mouth in surprise, cry, curl lip in contempt, smile with narrowed eyes, wrinkle nose in disgust, grin, clench teeth, shrink face in fear, glare angrily with tense face, sob, laugh wildly, lower head and smile shyly, puff cheeks angrily, make face, frown, act cute, look thoughtful, enjoy and wink, frown and close eyes, slight frown, look aggrieved, look sad, look shocked, look confused, bitter smile, tearful stare.

Sports - Ball Sports: golf, football, ping pong, bowling, ice hockey, billiards, softball, squash, handball, volleyball, field hockey, cricket, baseball, rugby, water polo, beach volleyball, basketball, tennis, badminton, lacrosse, frisbee, darts, shot put, hammer throw, hold racket, swing racket, hold ball, throw ball, catch ball.

Sports - Athletics: run, sprint, middle-distance running,  long-distance running, orienteering, tug of war, javelin, race walking, cross-country skiing, hurdles, jump rope, long jump, high jump, triathlon, shot put, marathon.

Sports - Equipment Sports: cycling, fencing, martial arts, fitness, dance, archery, yoga, weightlifting, equestrian, skateboarding, mountaineering, shooting, racing, wrestling, boxing, gymnastics, kendo, spinning, cheerleading, motocross, rock climbing, sanda, pilates, skydiving, judo, paragliding, esports, karate, trampoline, fishing.

Sports - Water Sports: swimming, rowing, surfing, sailing, paddleboarding, water skiing, diving, kayaking, dragon boat, water aerobics, aquatics-diving.

Sports - Winter Sports: skiing, biathlon, curling, snowboarding, freestyle skiing, figure skating, ski jumping, alpine skiing.

Work - Interpersonal Interaction: meeting discussion, customer consultation, first aid, guidance, directing, teaching, negotiation, greeting guests, bowing, interview, being interviewed, inspection.

Work - Device Interaction: drive, dig, warehouse inventory check, logging, standing guard, field sowing, parcel sorting, carrying, operating CNC machine, using microscope, circuit welding, breaking wall, programming, sewing, conducting experiment, gardening.




\end{document}